\documentclass[a4paper,fleqn]{cas-dc}
\usepackage[numbers,sort&compress]{natbib}
\usepackage{amsmath,amssymb}
\usepackage{stfloats}

\hypersetup{hidelinks}
\newcommand{\Fig}[1]{Fig.~\ref{fig:#1}}
\newcommand{\Tab}[1]{Table~\ref{tab:#1}}
\newcommand{\Sec}[1]{Section~\ref{sec:#1}}
\newcommand{\op}[1]{\operatorname{#1}}
\graphicspath{{figures/}}

\begin{document}
\shorttitle{SC-KAN: Selective Conditional Injection for Pansharpening with KANs}
\shortauthors{Y. Shen et~al.}
\title[mode=title]{SC-KAN: Selective Conditional Injection for Pansharpening with Kolmogorov--Arnold Networks}

\author[1,2]{Yuxiang Shen}[orcid=0009-0001-0920-2747]
\credit{Conceptualization, Methodology, Software, Investigation, Validation, Writing -- original draft, Writing -- review \& editing}

\author[1,2]{Xueheng Li}
\credit{Methodology, Investigation, Validation, Writing -- review \& editing}

\author[3]{Xuanhua He}[orcid=0009-0004-6637-853X]
\credit{Conceptualization, Methodology, Writing -- review \& editing}

\author[1,2]{Yu Wang}
\credit{Validation, Investigation, Writing -- review \& editing}

\author[4]{Yingying Wang}
\credit{Methodology, Investigation, Writing -- review \& editing}

\author[1]{Chengjun Xie}
\credit{Supervision, Writing -- review \& editing}

\author[1]{Jie Zhang}[orcid=0000-0002-0853-4379]
\cormark[1]
\ead{zhangjie@iim.ac.cn}
\credit{Conceptualization, Supervision, Writing -- review \& editing}

\affiliation[1]{organization={Hefei Institutes of Physical Science, Chinese Academy of Sciences},
    city={Hefei},
    postcode={230031},
    country={China}}
\affiliation[2]{organization={University of Science and Technology of China},
    city={Hefei},
    postcode={230026},
    country={China}}
\affiliation[3]{organization={The Hong Kong University of Science and Technology},
    city={Hong Kong},
    country={China}}
\affiliation[4]{organization={Huaqiao University},
    city={Xiamen},
    postcode={361021},
    country={China}}

\cortext[cor1]{Corresponding author.}

\begin{abstract}
Pansharpening fuses spectral information from low-resolution multispectral (LRMS) images with spatial details from panchromatic (PAN) images to reconstruct high-resolution multispectral imagery. Kolmogorov--Arnold networks (KANs) introduce learnable univariate splines on network edges, providing flexible nonlinear representation for modeling cross-modal injection that varies with local spatial structure and spectral bands. However, directly applying KANs to pansharpening faces two key challenges: \textbf{role mismatch}, where replacing dense convolutional projections with KANs weakens local spatial bias and adds heavy cost with minimal accuracy gain; and \textbf{scale mismatch}, where deploying conditional KAN modules at high resolutions is vulnerable to high-frequency pixel fluctuations, leading to noticeable performance degradation. To address both issues, we propose the \textbf{Selective Conditional Injection Network (SC-KAN)}, which keeps gated convolutional backbones for dense feature extraction and focuses KANs on compact channel calibration and low-resolution cross-modal interaction. Specifically, dual branches first extract PAN and upsampled LRMS features and calibrate them with a KAN Channel Attention Block (KAN-CAB). Next, a five-level U-shaped KAN Multiscale Conditional Injection (KMCI) module selectively deploys KAN Conditional Modulation (KCM) at low-resolution encoder stages and KAN Local Aggregation (KLA) at corresponding decoder stages, while finer scales retain convolutional conditioning. Finally, residual fusion combines the refined features to reconstruct the output. Experiments on WorldView-II, WorldView-III, and GaoFen-2 demonstrate state-of-the-art reconstruction quality. Ablation, scale, and cost analyses further confirm SC-KAN's dual advantage in accuracy and efficiency over direct projection replacement and full-scale KAN deployment. The source code and checkpoints are available at \url{https://github.com/Xiaoxiang100/sc-kan}.
\end{abstract}
\maketitle

\section{Introduction}

High-resolution multispectral imagery provides rich spatial detail and spectral information for remote sensing tasks such as environmental monitoring, land-cover analysis, and urban planning. Due to the hardware trade-off between spatial and spectral resolution, optical satellites typically acquire a low-resolution multispectral (LRMS) image and a high-resolution panchromatic (PAN) image separately. Pansharpening fuses these two complementary observations to reconstruct high-resolution multispectral imagery. Doing so requires recovering fine spatial structures from PAN while preserving the original spectra of LRMS, making effective cross-modal information exchange critical to reconstruction quality.

Early pansharpening methods mainly rely on component substitution (CS), multiresolution analysis (MRA), and variational optimization (VO) \cite{vivone2015critical,ucl}. Because these approaches depend on hand-crafted fusion rules and image priors, their ability to handle complex spatial--spectral relationships remains limited. Deep learning addresses this limitation by learning the fusion and reconstruction mapping directly from data \cite{deng2022machine}. PNN \cite{pnn} first brought convolutional networks into pansharpening, and PanNet \cite{pannet} incorporated domain priors through high-pass learning and a spectral residual connection. Subsequent work moved beyond stronger feature extractors toward better cross-modal interaction: PanFormer \cite{panformer} adopts attention for feature extraction and cross-modal fusion, Pan-Mamba \cite{panmamba} structures information flow through channel swapping and cross-modal state-space modules, and Freq-RWKV \cite{freqrwkv} coordinates spatial--frequency recurrent scanning across granularities. By strengthening spatial detail representation and cross-modal coupling, these methods have steadily improved reconstruction quality and underscored the value of task-tailored network design.

Each architectural family brings distinct strengths along with practical constraints. Convolutional networks offer local connectivity and weight sharing that suit edge and texture extraction, yet standard local convolutions must rely on deep stacking or auxiliary modules to expand their interaction range. Transformers build content-dependent relationships through attention for more flexible cross-modal exchange, but global spatial attention scales quadratically with the number of pixels, and windowed variants require extra mechanisms for cross-window communication. State-space models offer an alternative that combines long-range propagation with linear sequence complexity; while Pan-Mamba \cite{panmamba} has shown their promise in pansharpening, two-dimensional imagery still requires careful sequence ordering and cross-modal interaction design to use them effectively.

A central challenge in cross-modal fusion is capturing the nonlinear interplay between local PAN structures and band-specific spectral responses. For example, an edge in the PAN image often marks a common boundary across all spectral bands, yet the contrast across it and how much detail should be injected depend strongly on the specific band and surrounding land cover. Motivated by the Kolmogorov--Arnold representation theorem, Kolmogorov--Arnold networks (KANs) \cite{kan} place learnable univariate splines on network edges so that response curves adapt during training, offering strong nonlinear fitting in compact low-dimensional spaces for such position- and band-dependent conditioning. Directly introducing KANs into pansharpening, however, faces two critical issues that govern real-world performance. The first is \textbf{role mismatch}. Prior studies on image classification and semantic segmentation show that replacing classifier heads with KANs or standard convolutions with convolutional KANs (CKANs) lowers accuracy while adding heavy computational and memory overhead \cite{kannotwork}. Our preliminary study (\Sec{projection}), which replaces the $1\times1$ convolutional channel projections in feature extraction blocks with KAN layers, confirms the same issue. Operating on high-dimensional, full-resolution features without effective spatial regularization fails to deliver stable gains (replacing either projection alone lowers PSNR by 0.0129--0.0387\,dB) and increases inference latency to $7.24\times$ and training time to $12.01\times$ of the baseline. The second is \textbf{scale mismatch}. Even when KANs are moved from dense feature extraction to cross-modal conditioning, applying them across all resolutions still degrades performance. At fine scales ($64\times64$ and $128\times128$), dense high-frequency edges, fine textures, and noise destabilize the optimization of flexible spline mappings, causing PSNR to drop sharply from 42.5709 to 42.1849\,dB under full-scale deployment (\Sec{scope}). By contrast, downsampled stages encode smoother, semantically coherent regional context that is well suited to compact spline mappings. Consequently, effective KAN design for pansharpening requires separating dense spatial feature extraction from nonlinear conditioning and restricting KAN modules to low-resolution scales.

Building on these findings, we propose the Selective Conditional Injection Network (SC-KAN), which retains gated convolutional backbones for dense feature extraction and dedicates KANs to compact channel calibration and low-resolution cross-modal conditioning. First, two branches extract modality-specific features from PAN and upsampled LRMS inputs, each ending with a KAN channel attention block (KAN-CAB) \cite{hsrkan} that reweights channels using global pooled statistics. Then, a five-level U-shaped KAN-based multiscale conditional injection module (KMCI) uses the concatenated PAN and upsampled LRMS images as a joint condition to progressively refine the multispectral features across scales. Specifically, in the encoder, KAN-based conditional modulation (KCM) predicts per-location scale and shift parameters from the joint condition to modulate the multispectral features; in the decoder, KAN-based local aggregation (KLA) uses a KAN to compute similarity weights within a local neighborhood and aggregates the neighboring condition features. Guided by our scale analysis, KCM and KLA are deployed only at the two low-resolution stages ($H/8$ and $H/16$) best suited for regional semantic conditioning, whereas finer scales retain convolutional conditional modulation and efficient conditional attention. Finally, the conditioned multispectral features are fused with PAN features to predict a residual added to the upsampled LRMS image.

In summary, our contributions are as follows:
\begin{itemize}
\item We identify the role and scale mismatches of KANs in pansharpening. Directly replacing dense projections brings no stable gain, and using KANs at high resolutions degrades reconstruction quality.
\item We propose SC-KAN with a U-shaped multiscale conditional injection module (KMCI). It places KANs only at low-resolution stages to adaptively inject joint PAN--LRMS conditions into multispectral features.
\item We evaluate SC-KAN on WorldView-II, WorldView-III, and GaoFen-2, where it achieves state-of-the-art results on both reduced- and full-resolution benchmarks. Ablation, scale, and cost comparisons also show that it offers high accuracy at low cost.
\end{itemize}

\section{Related Work}

\subsection{Pansharpening}

Pansharpening methods are broadly divided into traditional and deep learning approaches. Traditional methods rely on component substitution, multiresolution analysis, or variational optimization \cite{vivone2015critical,ucl}, fusing spatial and spectral information through hand-crafted rules and image priors. Deep learning instead learns spatial--spectral mappings directly from data \cite{deng2022machine}: PNN, PanNet, and MSDCNN build on convolutional and residual learning \cite{pnn,pannet,msdcnn}, while GMSCN combines lightweight non-local modeling with multiscale context fusion \cite{gmscn}. To strengthen cross-modal interaction, PanFormer, Pan-Mamba, and Freq-RWKV introduce attention, state-space modeling, and dual-domain recurrent scanning \cite{panformer,panmamba,freqrwkv}. Other designs exploit complementary cues more explicitly: BUGPan regulates recursive fusion with spatial--frequency uncertainty \cite{bugpan}, BFP-Net integrates multiscale representations via a dual-domain pyramid \cite{bfpnet}, and DDIF guides reconstruction with style and wavelet conditions \cite{ddif}. A separate line of work learns from a single PAN--MS pair, with ZS-Pan combining reduced-resolution supervised learning and full-resolution unsupervised optimization \cite{zspan}, and UCL learning variational fusion coefficients directly at full resolution \cite{ucl}. Unlike methods that design fusion operators within conventional linear/convolutional projections or sequence-attention frameworks, we target the nonlinear dependence of detail injection on local structure and spectral content, studying where KANs are effective for cross-modal conditioning and refining multispectral features via low-resolution modulation and local aggregation.

\subsection{KANs in vision and image fusion}

Inspired by the Kolmogorov--Arnold representation theorem, KANs place learnable univariate functions on network edges as an alternative parameterization to multilayer perceptrons \cite{kan}. Subsequent vision models embed KAN layers into standard architectures, such as U-KAN for medical image segmentation and generation \cite{ukan} and KAT, which replaces transformer MLPs with grouped rational-function KANs \cite{kat}. However, studies on classification and segmentation report that directly replacing linear classifiers or convolutional layers with KAN or convolutional KAN variants often fails to yield consistent accuracy gains, and can instead suffer from performance degradation and heavy memory overhead due to poor adaptation to high-dimensional visual features \cite{kannotwork}. This suggests that the practical value of KANs in vision lies less in wholesale layer replacement than in assigning splines to compact, well-matched roles.

In image fusion, HSR-KAN employs KAN-Fusion and KAN-CAB to merge hyperspectral and multispectral features and recalibrate spectral channels \cite{hsrkan}, while KANDiff combines KANs with diffusion models for hyperspectral--multispectral fusion \cite{kandiff}. For pansharpening, PAKAN predicts spline weights from input features so that its nonlinear mapping adapts at inference time, using these mappings for feature modulation before multiplying spatially and channel-adaptive branches for residual fusion \cite{pakan}. Rather than embedding KANs into dense backbones or full-scale feature transforms, SC-KAN systematically examines which functional roles and spatial scales benefit from spline mappings. By keeping gated convolutional backbones for stable spatial extraction and confining KANs to compact channel calibration and low-resolution cross-modal conditioning, our design avoids high-frequency spline instability while delivering simultaneous gains in reconstruction accuracy and computational efficiency.

\section{Method}

\subsection{Preliminaries}

For an input $\boldsymbol{x}\in\mathbb R^{d_{\mathrm{in}}}$, the $j$th output of a KAN layer is
\begin{equation}
y_j=\sum_{i=1}^{d_{\mathrm{in}}}\phi_{ji}(x_i),
\end{equation}
where $\phi_{ji}$ is the learnable univariate function on the edge from input $i$ to output $j$. The original KAN combines a base activation with a B-spline expansion \cite{kan},
\begin{equation}
\phi(x)=w_b\,\mathrm{SiLU}(x)+w_s\sum_k c_k B_k(x).
\end{equation}
Here $B_k$ is a locally supported B-spline basis function, $c_k$ is a learnable coefficient, and $w_b$ and $w_s$ control the base and spline branches, respectively. This parameterization allows a network to fit complex nonlinear response surfaces adaptively in compact low-dimensional spaces. When applied directly to high-dimensional, high-resolution visual feature maps, however, evaluating per-edge spline bases sharply increases memory and computation, and the extra degrees of freedom make the mapping more sensitive to high-frequency spatial perturbations. For matrix-friendly computation, we adopt Efficient-KAN \cite{efficientkan}, which reformulates per-edge evaluations as basis expansion followed by matrix multiplication. In the preliminary study, $\mathcal K_{a\to b}$ denotes a single KAN layer with input width $a$ and output width $b$; in the subsequent calibration, modulation, and local aggregation modules, compact two-layer KAN mappings generate channel weights, local modulation parameters, and cross-modal neighborhood scores, respectively.

\subsection{Preliminary Study on KAN-Based Feature Transformation}
\label{sec:projection}

Whether the flexible approximation capability of KANs translates into stronger feature extraction for pansharpening requires empirical verification. We therefore conduct a controlled study in which convolutional channel projections inside the feature extractor are directly replaced by KAN layers. Using a dual-branch baseline without KMCI, each branch extracts shallow features from PAN or upsampled LRMS, applies eight gated residual blocks, and finishes with the same channel calibration across all variants, followed by convolutional fusion and residual reconstruction. Only the channel projections inside the gated residual blocks vary. For a block input $X$, the gated design follows Restormer \cite{restormer},
\begin{equation}
\begin{aligned}
\lbrack U,V\rbrack&=\op{Split}\bigl(D(P_{\mathrm{in}}(\op{LN}(X)))\bigr),\\
Y&=X+P_{\mathrm{out}}\bigl(\op{GELU}(U)\odot V\bigr).
\end{aligned}
\end{equation}
Here $D$ denotes $3\times3$ depthwise convolution, $\op{LN}$ denotes layer normalization, and $P_{\mathrm{in}}$ and $P_{\mathrm{out}}$ are $1\times1$ channel projections. A base width of 32 and a gated hidden width of 85 give projection dimensions of $32\to170$ and $85\to32$.

Conv-Backbone retains both convolutional projections. KAN-In replaces only $P_{\mathrm{in}}$ with $\mathcal K_{32\to170}$, KAN-Out replaces only $P_{\mathrm{out}}$ with $\mathcal K_{85\to32}$, and KAN-InOut replaces both. Each KAN layer acts on a channel vector and shares its parameters across spatial locations. Replacements apply to all eight blocks in each branch and preserve depthwise convolution, gating, normalization, and residual connections. All four configurations are trained for 300 epochs on WorldView-II (WV2) with activation checkpointing, which enables KAN-InOut to fit on a single GPU. Inference latency is measured in FP32 with checkpointing disabled.

\begin{figure*}[t]
\centering
\includegraphics[width=\textwidth]{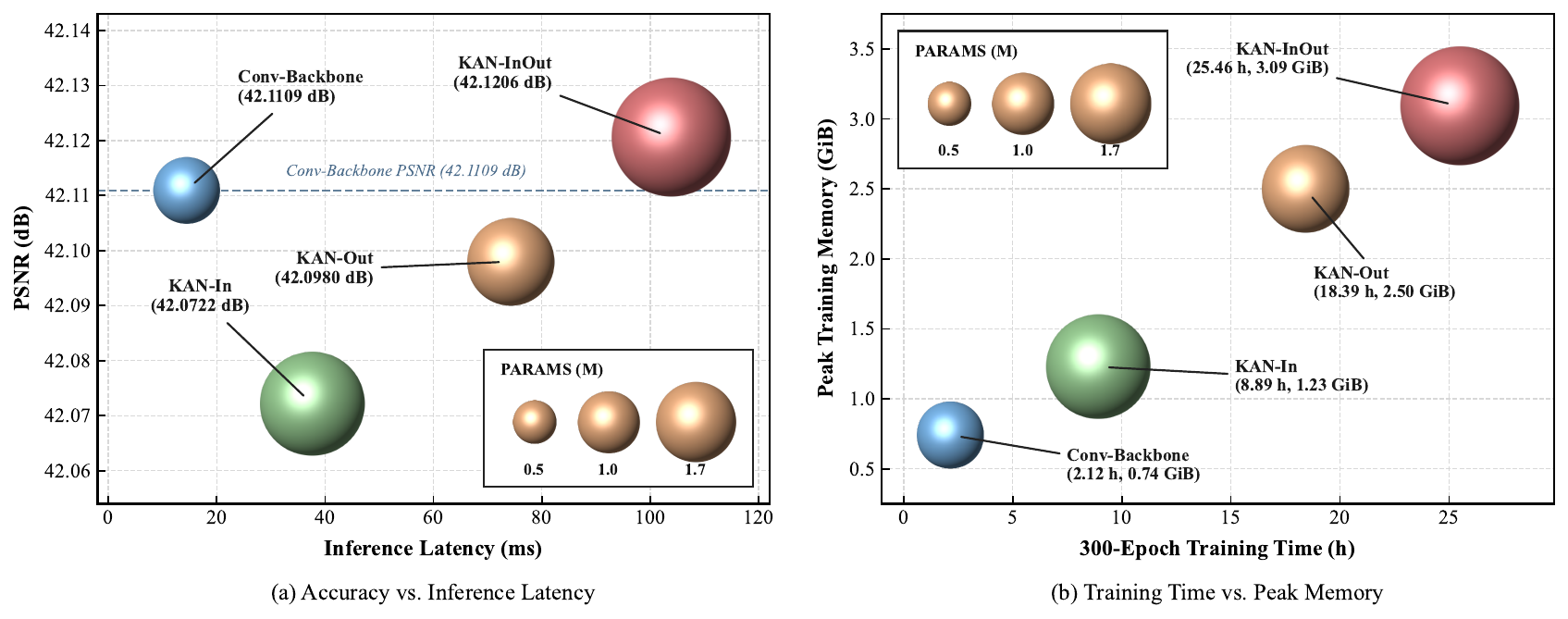}
\caption{Accuracy and computational cost of channel-projection replacement in gated residual blocks. (a) Accuracy vs. Inference Latency. The dashed line marks the Conv-Backbone PSNR. (b) Training Time vs. Peak Memory over 300 epochs. Bubble size in both panels represents the number of parameters (M).}
\label{fig:projection}
\end{figure*}

As shown in \Fig{projection}, KAN-Out and KAN-In reduce PSNR by 0.0129 and 0.0387\,dB, respectively. KAN-InOut raises PSNR from 42.1109 to 42.1206\,dB (a gain of only 0.0097\,dB) while increasing per-image latency from 14.33 to 103.80\,ms ($7.24\times$). Training takes 2.12, 8.89, 18.39, and 25.46\,h for Conv-Backbone, KAN-In, KAN-Out, and KAN-InOut, respectively; KAN-InOut thus takes $12.01\times$ as long to train as Conv-Backbone, and peak training memory rises from 0.74 to 3.09\,GiB even with activation checkpointing.

These findings agree with prior evidence from classification and segmentation that replacing standard convolutions with convolutional KANs (CKANs) degrades accuracy while inflating memory and compute \cite{kannotwork}. In pansharpening, this reflects a role mismatch: KANs are suited to compact, low-dimensional mappings, whereas these projections map wide channels ($32\to170$ and $85\to32$) across full-resolution ($128\times128$) feature maps. Depthwise convolutions and gating already provide spatial filtering and nonlinearity. Replacing these linear projections with KAN layers adds heavy per-pixel computation and redundant parameters without helping spatial or cross-modal modeling, so it brings no stable PSNR gain. SC-KAN therefore keeps the gated convolutional blocks for dense feature extraction and uses KANs only for channel calibration and low-dimensional cross-modal conditioning.

\subsection{Overall Network Architecture}
\label{sec:architecture}

\begin{figure*}[t]
\centering
\includegraphics[width=\textwidth]{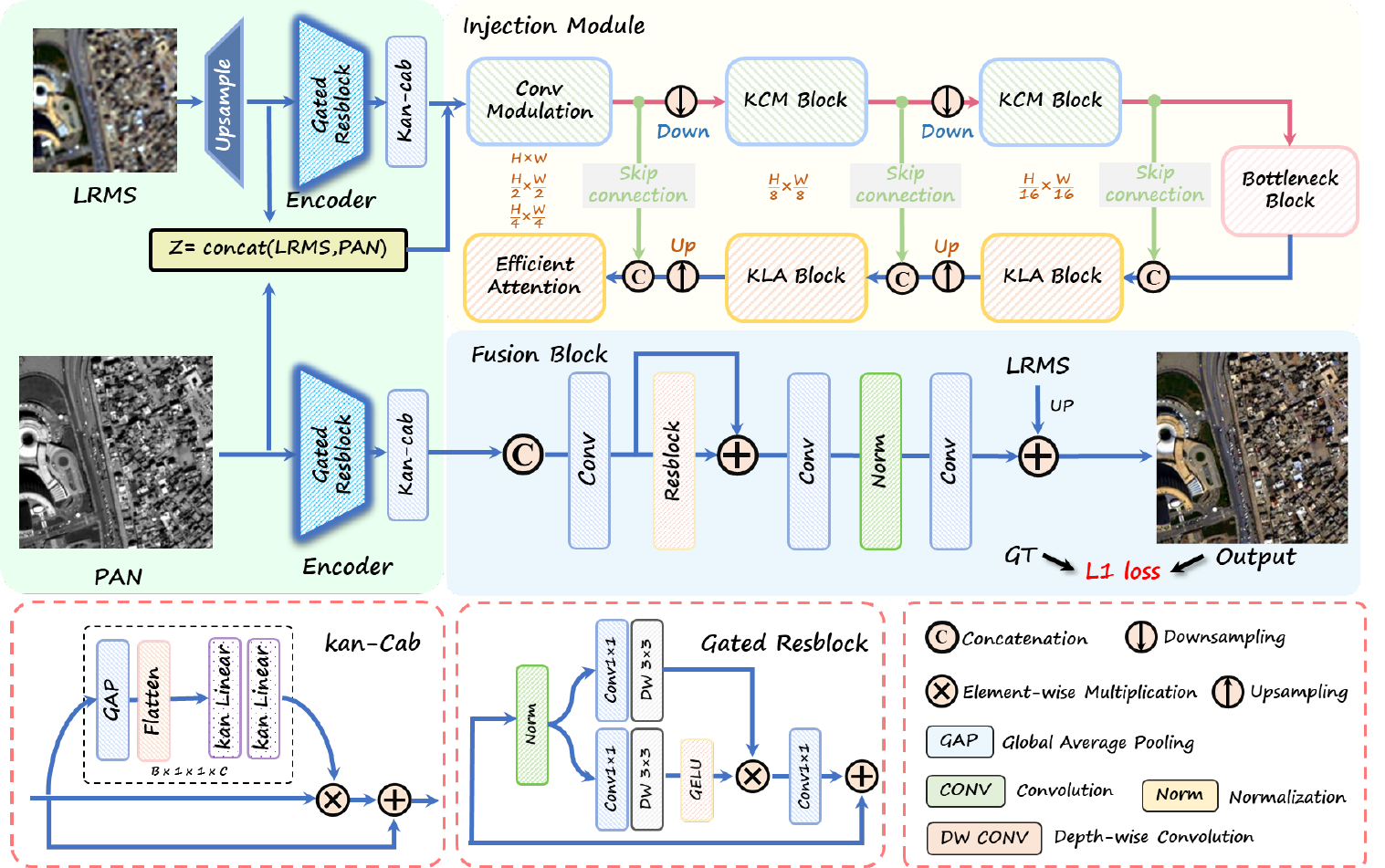}
\caption{Overview of the proposed SC-KAN architecture. Separate branches extract and calibrate upsampled LRMS and PAN features. KMCI uses their image-level concatenation as the joint condition. KCM operates in the encoder at $H/8$ and $H/16$, and KLA operates at the corresponding decoder levels. Finer levels use convolutional conditional modulation and efficient conditional attention. The reconstruction head predicts a residual on the upsampled LRMS image. The lower panels illustrate KAN-CAB, the gated residual block, and the operators, where $H$ and $W$ are the PAN image dimensions.}
\label{fig:architecture}
\end{figure*}

SC-KAN consists of dual-branch feature extraction, multiscale conditional injection, and fusion reconstruction (\Fig{architecture}). We upsample the LRMS input to PAN resolution and extract shallow features with independent convolutional branches. Gated convolutional residual blocks then use depthwise convolution to capture local spatial information and gating to adapt feature responses. At each branch output, KAN-CAB calibrates channels using global descriptors \cite{hsrkan}. For $F\in\mathbb R^{C\times H\times W}$,
\begin{equation}
\begin{aligned}
z&=\op{GAP}(F),\qquad w=\mathcal K_{\mathrm{cab}}(z),\\
F_{\mathrm{cal}}&=F+F\odot w .
\end{aligned}
\end{equation}
Global average pooling ($\op{GAP}$) yields a vector of channel statistics. The two-layer mapping $\mathcal K_{\mathrm{cab}}$ generates the channel weights $w$, which are broadcast across the spatial dimensions for elementwise multiplication. 

Let $M$ and $P$ denote LRMS and PAN, respectively, and let $\widetilde M=\op{Up}(M)$ denote nearest-neighbor upsampling. The two feature extraction and calibration paths give
\begin{equation}
F_M=\op{Extract}_M(\widetilde M),\quad F_P=\op{Extract}_P(P).
\end{equation}
KMCI takes the channel concatenation $[\widetilde M,P]$ as a joint condition and refines $F_M$ through encoder modulation and decoder aggregation. Skip connections support multiscale recovery. A convolutional fusion module combines the refined features with $F_P$, and a reconstruction head with channel attention predicts the residual:
\begin{equation}
\begin{aligned}
\widehat F_M&=\op{KMCI}\bigl(F_M,[\widetilde M,P]\bigr),\\
\widehat M&=\op{Rec}\bigl(\op{Fuse}(\widehat F_M,F_P)\bigr)+\widetilde M .
\end{aligned}
\end{equation}

\subsection{KAN-Based Multiscale Conditional Injection}

Cross-modal injection requires two complementary operations: adapting existing feature responses to the observations and selecting the condition information relevant to the current reconstruction. KCM predicts scales and shifts from local descriptors in the encoder, while KLA derives decoder aggregation weights from query--neighbor relationships (\Fig{modules}).

KMCI has five U-shaped levels with 32 channels per scale. For a $128\times128$ input, the spatial resolutions are $128\times128$, $64\times64$, $32\times32$, $16\times16$, and $8\times8$. The joint observation is aligned with each feature scale by spatial downsampling,
\begin{equation}
Z_l=\op{Down}_l\bigl([\widetilde M,P]\bigr),\quad l\in\{1,2,3,4,5\}.
\end{equation}
Here $\op{Down}_l$ denotes the spatial downsampling operator at level $l$, reducing to the identity mapping at the finest level. For brevity, we write $X$ and $Z$ for the feature and joint condition at the current level.

In this multiscale hierarchy, fine stages ($128\times128$, $64\times64$, and $32\times32$) are dominated by dense pixel-level edges and local textures with strong high-frequency fluctuations, whereas the coarser stages ($16\times16$ and $8\times8$) capture smoother, more regionally coherent spatial--spectral context. Because high-degree-of-freedom splines are prone to overfitting and unstable modulation under high-frequency variations but model nonlinear conditioning reliably in smoother contextual spaces, we deploy KCM and KLA only at the $16\times16$ and $8\times8$ stages. Finer scales retain convolutional conditional modulation in the encoder and efficient conditional attention in the decoder. Operating at these two coarse levels also shrinks the number of spatial locations processed by KANs to $1/64$ and $1/256$ of the input resolution, naturally keeping computation and memory under control. \Sec{scope} verifies this selective placement experimentally.

\subsubsection{KAN-Based Conditional Modulation}

KCM exploits the spatial detail of PAN and the spectral context of LRMS to adapt multispectral features (\Fig{modules}(a)). It computes a compact joint descriptor at each location and uses a shared mapping to predict scales and shifts,
\begin{equation}
\begin{aligned}
D&=\op{Embed}(Z), & [A,B]&=\mathcal K_{\mathrm{mod}}(D),\\
\gamma_f&=1+\eta\tanh(A), & \beta_f&=\eta\tanh(B).
\end{aligned}
\end{equation}
The embedding uses local convolution, group normalization, SiLU, and Tanh to produce eight channels. The pointwise $8\to8\to64$ KAN mapping shares weights across locations, and its output splits evenly into $A$ and $B$. The factor $\eta=0.1$ limits the amplitude of the scale and shift adjustments. KCM applies them elementwise,
\begin{equation}
Y=\op{Proj}(X)\odot\gamma_f+\beta_f ,
\end{equation}
where $\op{Proj}$ is a $1\times1$ convolution. The KAN thus learns nonlinear adjustments in an eight-dimensional condition space while preserving the spatial layout. Zero initialization of the final KAN layer's output weights makes the initial output equal to the projected input, and a convolutional residual unit processes the modulated features.

\subsubsection{KAN-Based Local Aggregation}

\begin{figure}[pos=htbp]
\centering
\includegraphics[width=\columnwidth]{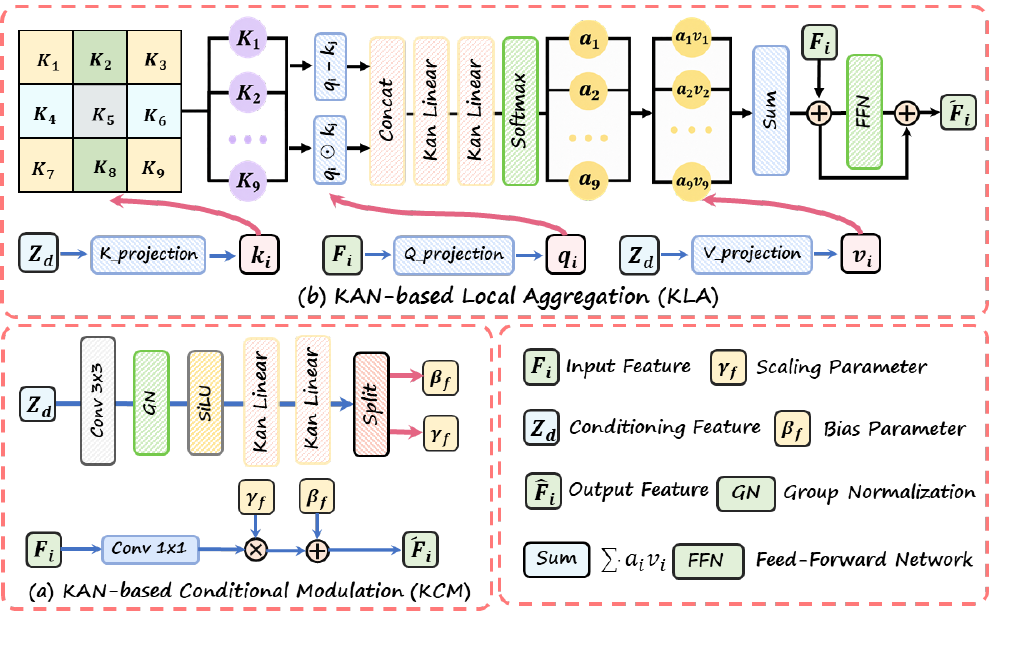}
\caption{(a) Encoder (bottom left): KCM maps local condition descriptors to scales and shifts for adaptive feature modulation. (b) Decoder (top): KLA scores relationships between query and neighboring condition features, normalizes the scores, and aggregates the corresponding values. }
\label{fig:modules}
\end{figure}

KLA uses decoder features as queries and scores how well candidate condition features in the local neighborhood match each query (\Fig{modules}(b)). Let $X$ denote the concatenation of the decoder and skip features. We apply group normalization ($\op{GN}$) to $X$ and project the resulting features and joint condition to queries, keys, and values:
\begin{equation}
\begin{gathered}
Q=\op{Proj}_q\bigl(\op{GN}(X)\bigr),\\
K=\op{Proj}_k(Z),\quad V=\op{Proj}_v(Z).
\end{gathered}
\end{equation}
The projection operators use $1\times1$ convolutions. The query $q_i$ and key $k_j$ have eight channels, and the value $v_j$ has 32. For each candidate $j$ in the $3\times3$ neighborhood $\mathcal N(i)$, KLA scores a concatenation of elementwise differences and products,
\begin{equation}
e_{ij}=\mathcal K_{\mathrm{agg}}\bigl([q_i-k_j,\,q_i\odot k_j]\bigr).
\end{equation}
The $16\to8\to1$ mapping $\mathcal K_{\mathrm{agg}}$ is shared across query locations and neighborhood candidates. The scores are normalized over the neighborhood and used to aggregate the values,
\begin{equation}
\begin{aligned}
a_{ij}&=\frac{\exp(e_{ij})}{\sum_{k\in\mathcal N(i)}\exp(e_{ik})},\\
y_i&=\sum_{j\in\mathcal N(i)}a_{ij}v_j .
\end{aligned}
\end{equation}
Reassembling the vectors $y_i$ into a spatial map $Y$, we project the result and combine it with the normalized input through a residual path,
\begin{equation}
\begin{aligned}
T&=\op{Proj}_{o}(Y)+\op{Proj}_{r}\bigl(\op{GN}(X)\bigr),\\
Y_{\mathrm{out}}&=T+\op{DropPath}\bigl(\op{FFN}(T)\bigr).
\end{aligned}
\end{equation}
Here $\op{Proj}_{r}$ maps the concatenated 64-channel input to 32 channels, and $\op{FFN}$ is a convolutional feed-forward network. The output passes to the decoder's convolutional residual unit. This local aggregation complements encoder-side modulation by selecting which nearby conditional information to inject.

\section{Experiments}

\subsection{Datasets and Benchmark}

We evaluate SC-KAN on WorldView-II (WV2), WorldView-III (WV3), and GaoFen-2 (GF2). Because ground-truth high-resolution multispectral images are unavailable, we follow the Wald protocol \cite{wald1997fusion} at reduced resolution, using degraded observations as input and the original multispectral images as reference. LRMS inputs are $32\times32$ patches, while PAN inputs and multispectral references are $128\times128$ patches, corresponding to a scale ratio of 4. We compare against SFIM \cite{sfim}, Brovey \cite{brovey}, IHS \cite{ihs}, GS \cite{gs}, GFPCA \cite{gfpca}, PanNet \cite{pannet}, MSDCNN \cite{msdcnn}, SRPPNN \cite{srppnn}, INNformer \cite{innformer}, SFINet \cite{sfinet}, MSDDN \cite{msddn}, PanFlowNet \cite{panflownet}, Pan-Mamba \cite{panmamba}, MMMamba \cite{mmmamba}, and Shuffle-Mamba \cite{shufflemamba}. At reduced resolution, we report peak signal-to-noise ratio (PSNR), structural similarity (SSIM), spectral angle mapper (SAM) \cite{sam}, and relative dimensionless global error in synthesis (ERGAS) \cite{ergas}. At full resolution, we evaluate spectral distortion $D_\lambda$, spatial distortion $D_s$, and the quality with no reference index (QNR) \cite{qnr}.

\subsection{Implementation Details}

All models are implemented in PyTorch and trained on a single NVIDIA GeForce RTX 3090 GPU with a batch size of 4. Models are trained for 300 epochs on WV2 and GF2 and 500 epochs on WV3 using an $\ell_1$ reconstruction loss and AdamW ($\beta_1=0.9$, $\beta_2=0.999$, weight decay $10^{-6}$). Initial learning rates are set to $2\times10^{-4}$ for WV2 and $5\times10^{-4}$ for WV3 and GF2, with cosine decay to $10^{-7}$. We clip the gradient norm at 1.0, apply random flips and rotations on WV2 and GF2, and fix the random seed to 42 for all experiments. All efficiency metrics (FLOPs, FP32 inference latency, peak training memory, and training time) are measured on the same RTX 3090 GPU under the WV2 $128\times128$ setting.

\subsection{Comparison with State-of-the-Art Methods}

\begin{table*}[t]
\centering
\caption{Reduced-resolution quantitative comparison with state-of-the-art methods on the WorldView-II, GaoFen-2, and WorldView-III datasets under the Wald protocol. SAM is reported in radians, arrows ($\uparrow$/$\downarrow$) indicate whether higher or lower values are better, and the best results (including ties at four-decimal precision) are highlighted in bold.}
\label{tab:reduced}
\small\setlength{\tabcolsep}{2.5pt}
\begin{tabular*}{\textwidth}{@{\extracolsep{\fill}}l*{12}{r}@{}}
\toprule
& \multicolumn{4}{c}{WorldView-II} & \multicolumn{4}{c}{GaoFen-2} & \multicolumn{4}{c}{WorldView-III} \\
\cmidrule(lr){2-5}\cmidrule(lr){6-9}\cmidrule(lr){10-13}
Method & PSNR$\uparrow$ & SSIM$\uparrow$ & SAM$\downarrow$ & ERGAS$\downarrow$
& PSNR$\uparrow$ & SSIM$\uparrow$ & SAM$\downarrow$ & ERGAS$\downarrow$
& PSNR$\uparrow$ & SSIM$\uparrow$ & SAM$\downarrow$ & ERGAS$\downarrow$ \\
\midrule
SFIM & 34.1297 & 0.8975 & 0.0439 & 2.3449 & 36.9060 & 0.8882 & 0.0318 & 1.7398 & 21.8212 & 0.5457 & 0.1208 & 8.9730 \\
Brovey & 35.8646 & 0.9216 & 0.0403 & 1.8238 & 37.2260 & 0.9034 & 0.0309 & 1.6736 & 22.5060 & 0.5466 & 0.1159 & 8.2331 \\
IHS & 35.6376 & 0.9176 & 0.0423 & 1.8774 & 37.7974 & 0.9026 & 0.0218 & 1.3720 & 22.5608 & 0.5470 & 0.1217 & 8.2433 \\
GS & 35.2962 & 0.9027 & 0.0461 & 2.0278 & 38.1754 & 0.9100 & 0.0243 & 1.5336 & 22.5579 & 0.5354 & 0.1266 & 8.3616 \\
GFPCA & 34.5581 & 0.9038 & 0.0488 & 2.1411 & 37.9443 & 0.9204 & 0.0314 & 1.5604 & 22.3344 & 0.4826 & 0.1294 & 8.3964 \\
PanNet & 40.8176 & 0.9626 & 0.0257 & 1.0557 & 43.0659 & 0.9685 & 0.0178 & 0.8577 & 29.6840 & 0.9072 & 0.0851 & 3.4263 \\
MSDCNN & 41.3355 & 0.9664 & 0.0242 & 0.9940 & 45.6847 & 0.9827 & 0.0135 & 0.6389 & 30.3038 & 0.9184 & 0.0782 & 3.1884 \\
SRPPNN & 41.4538 & 0.9679 & 0.0233 & 0.9899 & 47.1998 & 0.9877 & 0.0106 & 0.5586 & 30.4346 & 0.9202 & 0.0770 & 3.1553 \\
INNformer & 41.6903 & 0.9704 & 0.0227 & 0.9514 & 47.3528 & 0.9893 & 0.0102 & 0.5479 & 30.5365 & 0.9225 & 0.0747 & 3.1142 \\
SFINet & 41.7244 & 0.9725 & 0.0220 & 0.9506 & 47.4712 & 0.9901 & 0.0102 & 0.5479 & 30.5901 & 0.9236 & 0.0741 & 3.0798 \\
MSDDN & 41.8435 & 0.9711 & 0.0222 & 0.9478 & 47.4101 & 0.9895 & 0.0101 & 0.5414 & 30.8645 & 0.9258 & 0.0757 & 2.9581 \\
Pan-Mamba & 42.2354 & 0.9729 & 0.0212 & 0.8975 & 47.6453 & 0.9894 & 0.0103 & 0.5286 & 31.1551 & 0.9299 & 0.0702 & 2.8942 \\
MMMamba & 42.3120 & 0.9733 & 0.0209 & 0.8888 & 47.9932 & 0.9902 & 0.0098 & 0.5126 & 31.2311 & 0.9305 & 0.0687 & 2.8950 \\
Shuffle-Mamba & 42.3428 & 0.9734 & 0.0208 & 0.8840 & 47.9180 & \textbf{0.9903} & 0.0097 & 0.5109 & 31.4005 & 0.9327 & \textbf{0.0676} & 2.8098 \\
SC-KAN (Ours) & \textbf{42.5709} & \textbf{0.9747} & \textbf{0.0204} & \textbf{0.8623} & \textbf{48.0239} & 0.9901 & \textbf{0.0096} & \textbf{0.5039} & \textbf{31.4150} & \textbf{0.9332} & \textbf{0.0676} & \textbf{2.8060} \\
\bottomrule
\end{tabular*}
\end{table*}

\begin{table}[pos=htbp]
\centering
\caption{Full-resolution non-reference quantitative comparison on WorldView-II. Arrows indicate the preferred direction, and the best values are in bold.}
\label{tab:full}
\small\setlength{\tabcolsep}{4pt}
\begin{tabular}{@{}lrrr@{}}
\toprule
Method & $D_\lambda\downarrow$ & $D_s\downarrow$ & QNR$\uparrow$ \\
\midrule
SFIM & 0.1403 & 0.1320 & 0.7826 \\
Brovey & 0.1026 & 0.1409 & 0.7728 \\
IHS & 0.1110 & 0.1556 & 0.7527 \\
GFPCA & 0.1139 & 0.1535 & 0.7532 \\
MSDCNN & 0.1063 & 0.1443 & 0.7683 \\
SRPPNN & 0.0998 & 0.1637 & 0.7548 \\
INNformer & 0.0995 & 0.1305 & 0.7858 \\
SFINet & 0.1034 & 0.1305 & 0.7827 \\
PanFlowNet & 0.0966 & 0.1274 & 0.7910 \\
Pan-Mamba & 0.0966 & 0.1272 & 0.7911 \\
Shuffle-Mamba & 0.0941 & 0.1266 & 0.7939 \\
SC-KAN (Ours) & \textbf{0.0927} & \textbf{0.1241} & \textbf{0.7971} \\
\bottomrule
\end{tabular}
\end{table}

\begin{figure*}[width=\textwidth,pos=t]
\centering
\includegraphics[width=\textwidth,height=.39\textheight,keepaspectratio]{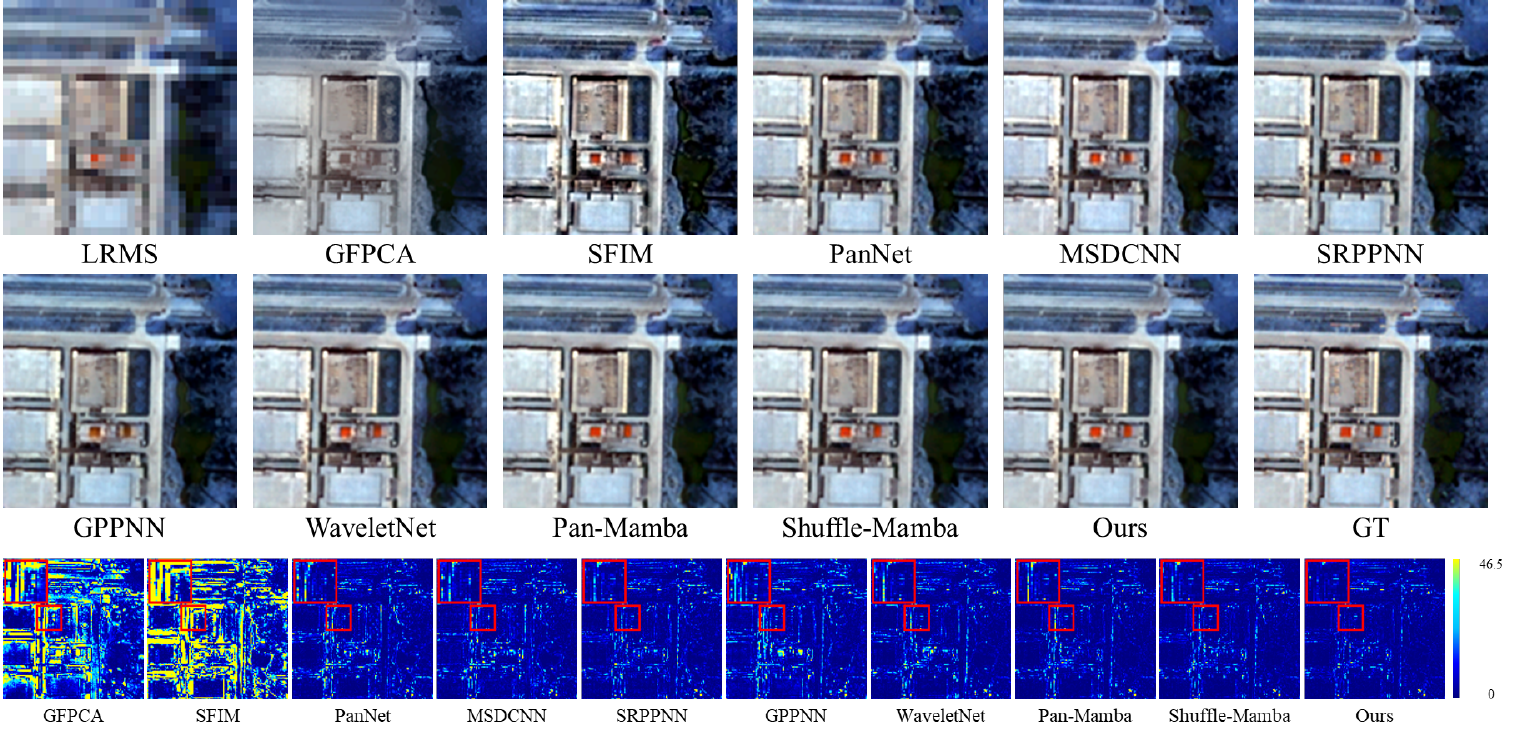}
\caption{Reduced-resolution visual comparison on WorldView-II. The top two rows show the images, and the bottom row shows mean squared error relative to the reference.}
\label{fig:wv2}
\vspace{1.0em}
\includegraphics[width=\textwidth,height=.39\textheight,keepaspectratio]{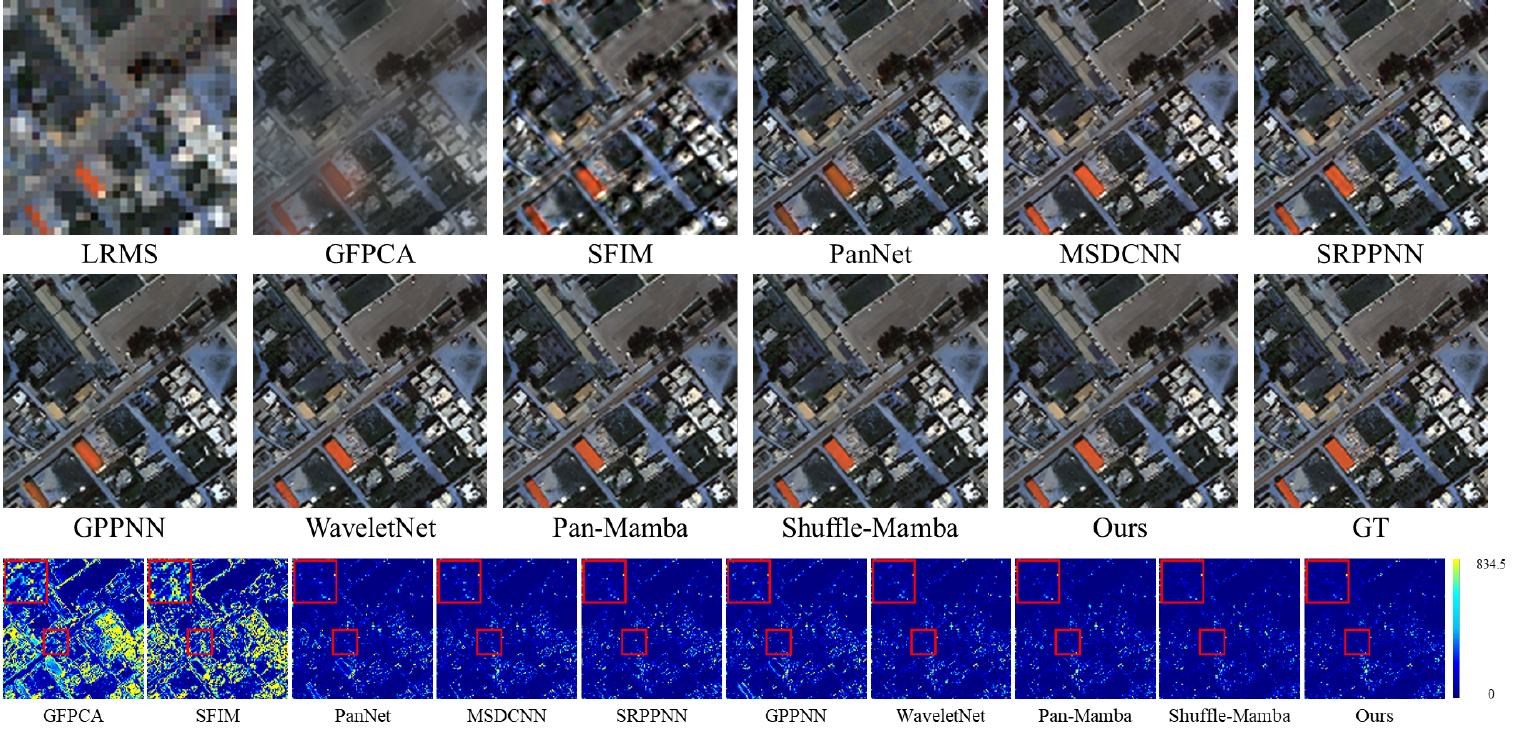}
\caption{Reduced-resolution visual comparison on WorldView-III. The top two rows show the images, and the bottom row shows mean squared error relative to the reference.}
\label{fig:wv3}
\end{figure*}

\noindent\textbf{Reduced-resolution evaluation.}
\Tab{reduced} summarizes the reduced-resolution comparisons across all three satellite datasets. Traditional component-substitution and multiresolution methods (SFIM, Brovey, IHS, GS, and GFPCA) lag substantially behind deep networks in both spatial detail recovery and spectral fidelity, while recent Mamba-based architectures (Pan-Mamba, MMMamba, and Shuffle-Mamba) consistently outperform earlier CNN and frequency-domain baselines. Across all three sensors, SC-KAN delivers state-of-the-art overall performance, ranking first on all four metrics on both WV2 and WV3 (tying Shuffle-Mamba on WV3 SAM at four-decimal precision) and achieving the best PSNR, SAM, and ERGAS on GF2 while closely approaching the top SSIM. Specifically, SC-KAN surpasses Shuffle-Mamba by +0.2281\,dB in PSNR on WV2 (42.5709 vs.\ 42.3428\,dB), outperforms MMMamba by +0.0307\,dB in PSNR on GF2 while lowering ERGAS to 0.5039, and leads Shuffle-Mamba on WV3 in PSNR (31.4150 vs.\ 31.4005\,dB), SSIM (0.9332 vs.\ 0.9327), and ERGAS (2.8060 vs.\ 2.8098). Visual comparisons on WV2 and WV3 (\Fig{wv2} and \Fig{wv3}) corroborate these quantitative gains: SC-KAN restores crisp building outlines and road textures while avoiding spectral shifts on rooftops and vegetated areas, yielding visibly darker, lower-error regions in the MSE residual maps along dense urban boundaries.

\noindent\textbf{Full-resolution evaluation.}
To test real-world applicability, we apply the reduced-resolution models directly in the full-resolution WV2 evaluation without retraining. As reported in \Tab{full}, traditional methods and several earlier CNN models exhibit pronounced spectral or spatial distortion (for example, $D_\lambda=0.1403$ for SFIM and $D_s=0.1637$ for SRPPNN), whereas recent state-space models raise QNR to 0.7911--0.7939. SC-KAN further reduces both spectral distortion ($D_\lambda=0.0927$) and spatial distortion ($D_s=0.1241$) to reach the highest QNR of 0.7971, outperforming all eleven competing methods across all three non-reference metrics. This confirms that selective low-resolution KAN conditioning generalizes reliably across scales without sacrificing spectral consistency at native sensor resolution.

\subsection{Ablation Study}
\begin{table}[pos=h!]
\centering
\caption{Component ablation study on WorldView-II evaluating KAN-CAB, KMCI, KCM, and KLA.}
\label{tab:ablation}
\small\setlength{\tabcolsep}{3pt}\renewcommand{\arraystretch}{1.28}
\begin{tabular}{@{}lrrrr@{}}
\toprule
Config. & PSNR$\uparrow$ & SSIM$\uparrow$ & SAM$\downarrow$ & ERGAS$\downarrow$ \\
\midrule
I & 42.1109 & 0.9722 & 0.0214 & 0.9076 \\
II & 42.4859 & 0.9741 & 0.0206 & 0.8709 \\
III & 42.4673 & 0.9740 & 0.0205 & 0.8696 \\
IV & 42.5136 & 0.9743 & 0.0205 & 0.8677 \\
V & 42.5527 & 0.9745 & \textbf{0.0204} & 0.8628 \\
SC-KAN (Ours) & \textbf{42.5709} & \textbf{0.9747} & \textbf{0.0204} & \textbf{0.8623} \\
\bottomrule
\end{tabular}
\end{table}
We use WV2 to assess channel calibration, multiscale injection, and the encoder and decoder conditional mechanisms. \Tab{ablation} summarizes the component comparisons. Configuration I removes the U-shaped injection module while retaining the dual gated branches, KAN-CAB, and convolutional reconstruction. Configuration II removes only KAN-CAB from the complete network. Configuration III (Conv-KMCI) retains KAN-CAB and uses convolutional conditional modulation and efficient conditional attention at all U-shaped levels. Configuration IV adds KCM at the $16\times16$ and $8\times8$ encoder stages and uses efficient conditional attention throughout the decoder. Configuration V adds KLA at the same decoder scales and retains convolutional modulation throughout the encoder. SC-KAN (Ours) uses both modules at the two coarse levels.

\noindent\textbf{Channel calibration.}
Comparing Configuration II with SC-KAN isolates the effect of channel calibration at the end of each feature extraction branch. Removing KAN-CAB lowers PSNR from 42.5709 to 42.4859\,dB while degrading SSIM, SAM, and ERGAS, confirming that adaptively reweighting modality-specific channel responses from global statistics provides better-aligned features for subsequent cross-modal injection.

\noindent\textbf{Multiscale injection and joint conditioning.}
Adding purely convolutional multiscale injection raises PSNR from 42.1109 (Configuration I) to 42.4673\,dB (Conv-KMCI) with consistent gains across the other metrics, verifying the benefit of progressive PAN--LRMS conditioning prior to fusion. Relative to Conv-KMCI, introducing KCM alone adds 0.0463\,dB and KLA alone adds 0.0854\,dB. Combining both modules reaches 42.5709\,dB, outperforming Conv-KMCI by 0.1036\,dB, KCM alone by 0.0573\,dB, and KLA alone by 0.0182\,dB, while achieving the best SSIM, SAM, and ERGAS in \Tab{ablation}.

\subsection{KMCI Deployment Scope and Accuracy--Efficiency Trade-off}
\label{sec:scope}

\subsubsection{Effect of Spatial Scale}

\begin{table}[pos=h!]
\centering
\caption{Cumulative KCM and KLA deployment on WorldView-II. Stage labels denote square feature maps by their side lengths in pixels. SAM is reported in radians. The best displayed values, including ties, are in bold.}
\label{tab:scope}
\small\setlength{\tabcolsep}{3pt}\renewcommand{\arraystretch}{1.28}
\begin{tabular}{@{}lrrrr@{}}
\toprule
Stages & PSNR$\uparrow$ & SSIM$\uparrow$ & SAM$\downarrow$ & ERGAS$\downarrow$ \\
\midrule
None (Conv-KMCI) & 42.4673 & 0.9740 & 0.0205 & 0.8696 \\
8 & 42.5558 & 0.9745 & \textbf{0.0204} & 0.8631 \\
16/8 & 42.5709 & \textbf{0.9747} & \textbf{0.0204} & 0.8623 \\
32/16/8 & \textbf{42.5757} & 0.9746 & \textbf{0.0204} & \textbf{0.8618} \\
64/32/16/8 & 42.5119 & 0.9742 & 0.0205 & 0.8678 \\
All five levels & 42.1849 & 0.9725 & 0.0212 & 0.8994 \\
\bottomrule
\end{tabular}
\end{table}

\begin{table*}[width=\textwidth,pos=b]
\centering
\caption{Accuracy and computational cost of different KAN designs on WorldView-II ($128\times128$, 300 epochs). FLOPs, FP32 single-image inference latency, peak training memory, and total training time are measured on the same RTX 3090 GPU, with the best PSNR highlighted in bold.}
\label{tab:cost}
\small
\begin{tabular*}{\textwidth}{@{\extracolsep{\fill}}lrrrrrr@{}}
\toprule
Method & Params (M) & FLOPs (G) & Latency (ms) & Peak Mem (GiB) & Train Time (h) & PSNR (dB)$\uparrow$ \\
\midrule
Conv-Backbone & 0.5357 & 15.74 & 14.33 & 0.74\textsuperscript{*} & 2.12 & 42.1109 \\
KAN-InOut & 1.7108 & 55.81 & 103.80 & 3.09\textsuperscript{*} & 25.46 & 42.1206 \\
Conv-KMCI & 1.5065 & 23.84 & 32.00 & 4.00 & 2.80 & 42.4673 \\
All-Scale KAN & 1.4275 & 25.78 & 49.00 & 19.00 & 7.00 & 42.1849 \\
SC-KAN (Ours) & 1.4749 & 23.87 & 27.00 & 4.16 & 3.28 & \textbf{42.5709} \\
\bottomrule
\end{tabular*}
\par\smallskip
{\footnotesize\raggedright
\textsuperscript{*} Training used activation checkpointing; KAN-InOut exceeds the 24-GiB GPU memory limit without it. The remaining configurations were trained without activation checkpointing.\par}
\end{table*}

To examine how spatial scale affects KAN conditioning, we progressively expand KCM and KLA from the coarsest level ($8\times8$) toward full resolution while keeping the rest of the architecture and training setup fixed. As shown in \Tab{scope}, reconstruction quality first improves, then saturates, and finally drops sharply at finer scales. Relative to Conv-KMCI (42.4673\,dB), deploying KCM and KLA at $8\times8$ alone lifts PSNR to 42.5558\,dB, and adding the $16\times16$ stage further raises PSNR to 42.5709\,dB alongside higher SSIM. Including $32\times32$ adds only 0.0048\,dB while slightly lowering SSIM, indicating saturation. Once deployment expands to $64\times64$ and full-scale $128\times128$, PSNR drops sharply to 42.5119 and 42.1849\,dB, respectively; All-Scale KAN loses 0.3860\,dB relative to the $16\times16$ and $8\times8$ setting, falls well below Conv-KMCI (\Tab{ablation}), and incurs substantially higher training cost (\Tab{cost}). This degradation at finer scales is likely because coarse feature maps are smoother and preserve regional context, whereas fine-scale features contain dense edges and high-frequency noise, consistent with prior observations that KANs are highly sensitive to noise \cite{kannotwork}. Restricting KCM and KLA to the $16\times16$ and $8\times8$ levels therefore retains the accuracy gain while using convolutional modules at higher resolutions.

\subsubsection{Accuracy and Cost Across KAN Integration Strategies}

\Tab{cost} benchmarks five integration strategies on the same RTX 3090 GPU under the WV2 $128\times128$, 300-epoch protocol. Conv-Backbone removes KMCI while keeping the dual gated branches, channel calibration, and residual fusion. KAN-InOut replaces both gated-block channel projections in Conv-Backbone with KANs. Conv-KMCI shares the five-level U-shaped architecture of SC-KAN but uses convolutional conditional modulation and efficient conditional attention at every scale. All-Scale KAN deploys KCM and KLA across all five levels.

As shown in \Tab{cost}, SC-KAN achieves the best balance between reconstruction accuracy and computational cost among the compared strategies. Compared with KAN-InOut, it improves PSNR by 0.4503\,dB (42.5709 vs.\ 42.1206\,dB) while reducing parameters by 13.8\% and FLOPs by 57.2\% (23.87 vs.\ 55.81\,G). It also runs $3.8\times$ faster at inference (27.00 vs.\ 103.80\,ms), shortens 300-epoch training from 25.46 to 3.28\,h, and requires only 4.16\,GiB of peak memory without activation checkpointing. By contrast, All-Scale KAN raises peak memory to 19.00\,GiB, latency to 49.00\,ms, and training time to 7.00\,h while lowering PSNR to 42.1849\,dB (0.3860\,dB below SC-KAN). Restricting KCM and KLA to the two low-resolution stages cuts peak memory by 78.1\% and nearly halves both inference latency and training time. Relative to Conv-KMCI, SC-KAN gains 0.1036\,dB in PSNR with slightly fewer parameters (1.4749 vs.\ 1.5065\,M), nearly identical FLOPs (23.87 vs.\ 23.84\,G), comparable peak memory (4.16 vs.\ 4.00\,GiB), and lower inference latency (27.00 vs.\ 32.00\,ms), showing that the improvement comes from low-resolution KAN conditioning rather than extra parameters or computation.

\section{Conclusion}

In this paper, we studied how to apply Kolmogorov--Arnold networks (KANs) effectively to pansharpening and identified two key obstacles behind naive deployment: a role mismatch in dense channel projections and a scale mismatch at high-resolution conditional stages. Guided by these findings, we proposed the Selective Conditional Injection Network (SC-KAN), which retains gated convolutional backbones for stable spatial feature extraction and restricts KANs to compact channel calibration (KAN-CAB) and low-resolution cross-modal conditioning (KCM and KLA within KMCI). Reduced-resolution experiments on WorldView-II, GaoFen-2, and WorldView-III, together with the full-resolution WorldView-II evaluation, verify state-of-the-art reconstruction quality. Ablation, deployment-scale, and accuracy--cost studies further confirm clear fusion gains with virtually unchanged parameter and FLOP budgets, outperforming both direct projection replacement and full-scale KAN deployment in accuracy and efficiency.

\printcredits

\section*{Declaration of competing interest}
The authors declare that they have no known competing financial interests or personal relationships that could have appeared to influence the work reported in this paper.

\section*{Data availability}
The benchmark pansharpening datasets used in this study (WorldView-II, WorldView-III, and GaoFen-2) are publicly available standard remote sensing benchmarks. The source code and trained checkpoints are publicly available at \url{https://github.com/Xiaoxiang100/sc-kan}.

\section*{Declaration of generative AI and AI-assisted technologies in the writing process}
During the preparation of this work the authors used large language models in order to improve language clarity and readability. After using these tools, the authors reviewed and edited the content as needed and take full responsibility for the content of the published article.

\bibliographystyle{model1-num-names}
\bibliography{references}
\end{document}